\documentclass[acmtog,nonacm,balance=false]{acmart}

\newcommand{\resulttab}{\small\setlength{\tabcolsep}{4pt}\renewcommand{\arraystretch}{1.15}}

\setcopyright{none}

\title{TokCap: All-in-Tokens Real-Time World-Grounded Video Motion Capture}

\author{Jun Dong}
\affiliation{%
  \institution{Tsinghua University}
  \country{China}
}

\author{Zhongyuan Hu}
\affiliation{%
  \institution{Tsinghua University}
  \country{China}
}

\author{Ronghui Li}
\affiliation{%
  \institution{Tsinghua University}
  \country{China}
}

\author{Jiazhi Shu}
\affiliation{%
  \institution{The Hong Kong University of Science and Technology}
  \country{China}
}

\author{Yunqi Zhao}
\affiliation{%
  \institution{Tsinghua University}
  \country{China}
}

\author{Yifei Zhu}
\affiliation{%
  \institution{Tohoku University}
  \country{Japan}
}

\author{Linchao Bao}
\affiliation{%
  \institution{Tencent}
  \country{China}
}

\author{Di Kang}
\affiliation{%
  \institution{Tencent}
  \country{China}
}

\author{Taku Komura}
\affiliation{%
  \institution{The University of Hong Kong}
  \country{China}
}

\author{Xiu Li}
\authornote{Corresponding author.}
\affiliation{%
  \institution{Tsinghua University}
  \country{China}
}

\renewcommand{\shortauthors}{Dong et al.}

\begin{abstract}
Streaming monocular motion capture must carry a person's motion state across partial observations and place the recovered motion in a metric world frame as the camera moves. We present \textbf{TokCap}, which predicts articulation, root motion, and body shape through a common categorical interface. Hard token indices carry the recovered state across windows, while distribution-based decoding reconstructs continuous motion. A frame-aligned masked predictor uses video and token history to recover the target frames in parallel within each bounded window. Finally, causal metric visual odometry and geometric updates based on image alignment and foot contact place the decoded body in world coordinates. Among existing streaming methods, TokCap achieves state-of-the-art local pose accuracy, temporal smoothness, and world-space trajectory fidelity across 3DPW and EMDB while reaching an estimated end-to-end throughput of 52.11\,FPS on an RTX~4090, with the core two-stage discrete token generator reaching 1,350\,FPS (0.74\,ms/frame). This work establishes a homogeneous discrete supervision paradigm for human motion capture and provides a natural token policy-space foundation for downstream reinforcement learning. Project page: \url{https://jundong-dev.github.io/TokCap-project-page/}.
\end{abstract}


\begin{teaserfigure}
  \centering
  \includegraphics[width=\textwidth]{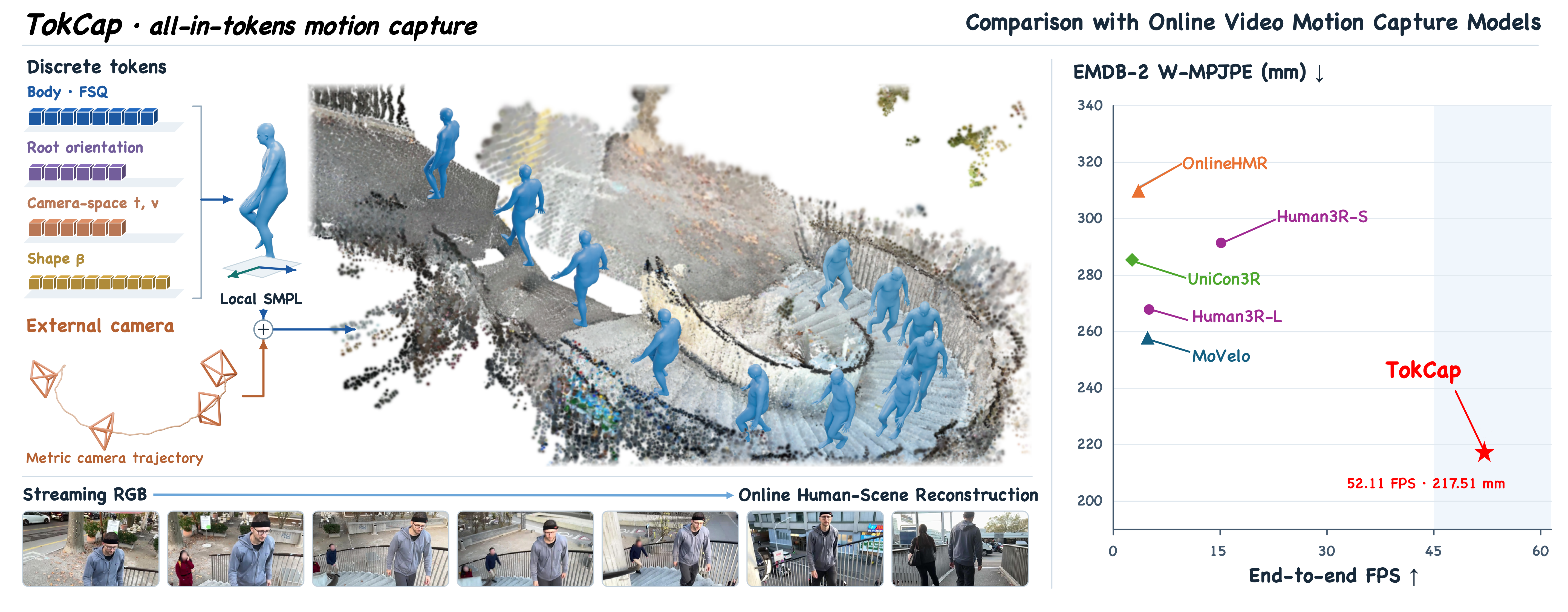}
  \Description{Left: TokCap predicts discrete tokens for body articulation, root orientation, camera-space translation and velocity, and shape, combines them with a metric camera trajectory, and reconstructs a stair ascent into a metric 3D scene from streaming RGB video. Right: EMDB-2 world-space MPJPE versus end-to-end throughput comparing TokCap against online video motion capture baselines.}
  \caption{\textbf{An all-in-tokens paradigm for online video motion capture.} Left: TokCap encodes local articulation, root orientation, camera-space translation/velocity, and body shape as discrete tokens, pairing decoded SMPL motion with a causal metric camera trajectory to reconstruct motion in world coordinates. Right: EMDB-2 world-space joint error (W-MPJPE) over 100-frame segments versus end-to-end throughput.}
  \label{fig:teaser}
\end{teaserfigure}

\begin{document}
\maketitle

\section{Introduction}
\label{sec:intro}

Recovering three-dimensional human motion from monocular RGB video underpins applications from character animation and speech--motion generation~\cite{dong2026duoflow} to motion analysis~\cite{shin2024wham}, requiring fine-grained local articulation alongside consistent displacement in a metric world frame. Under a moving camera, however, observations entangle articulated pose, root locomotion, and camera ego-motion~\cite{sun2023trace}. Streaming capture intensifies this ill-posedness: rather than optimizing over an entire video, each update must commit estimates from partial, causal observations within the pipeline's latency and compute budget~\cite{zhang2024proxycap}.

Video-based mesh recovery aggregates temporal cues to improve camera-space consistency~\cite{kocabas2020vibe,choi2021tcmr,shen2023glot}, while global pipelines disentangle ego-motion via offline camera reconstruction or gravity-aligned frames~\cite{ye2023slahmr,wang2024tram,shen2024gvhmr}. Recent streaming systems operate online through incremental camera tracking, recurrent human--scene reconstruction, or feedback from prior estimates~\cite{onlinehmr2026,chen2025human3r,li2026movelo}. Propagating continuous pose estimates across windows risks compounding regression error, whereas discrete pose recovery and motion synthesis show that human kinematics admit compact categorical vocabularies~\cite{dwivedi2024tokenhmr,zhang2023t2mgpt,guo2024momask}. Repurposing discrete codes as an explicit streaming state offers a structured alternative---carrying learned kinematic priors across windows while encoding uncertainty through categorical distributions.

Adopting discrete tokens as streaming state poses three coupled challenges. First, the discrete state must jointly capture local articulation, root kinematics, and body shape without sacrificing continuous reconstruction fidelity. Second, within a bounded buffering horizon, the predictor must leverage temporal context to resolve occlusion and viewpoint ambiguities while maintaining responsiveness. Third, the recovered motion must be anchored to a causal, metrically scaled camera trajectory, since camera pose or scale errors induce substantial world-space drift even under accurate articulation.

\begin{figure*}[t]
  \centering
  \includegraphics[width=\textwidth]{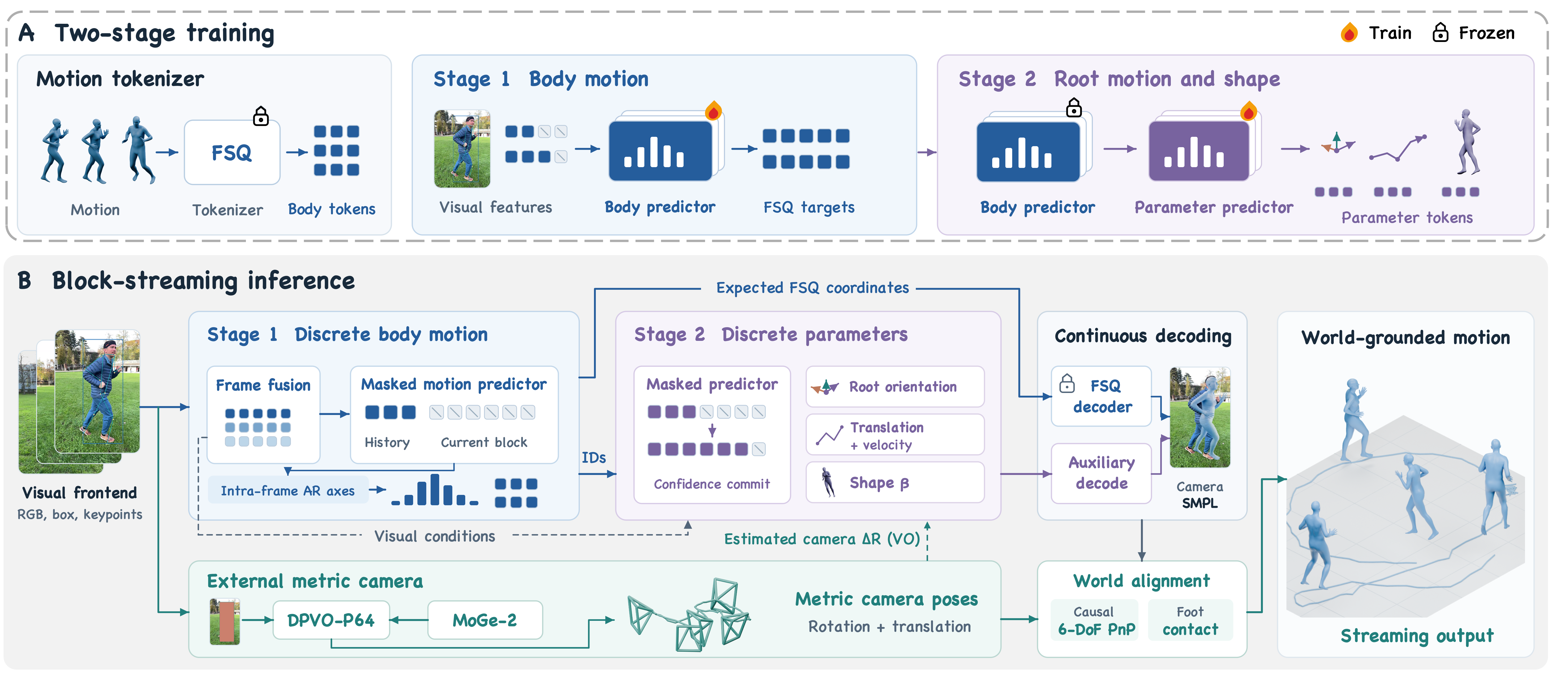}
  \Description{Overview of TokCap showing (A) two-stage training with a frozen FSQ motion tokenizer, Stage 1 body predictor, and Stage 2 root-motion and shape predictor, and (B) block-streaming inference combining frame-aligned visual fusion, masked body and auxiliary token prediction, external 15 Hz Stride-2 DPVO-P64 and 1.5 Hz MoGe-2 metric camera tracking, continuous distribution decoding, and causal 6-DoF PnP and foot-contact world alignment.}
  \caption{\textbf{Overview of TokCap.} (A)~Two-stage training freezes the FSQ body tokenizer, trains the Stage~1 body predictor, and then trains the Stage~2 root-motion and shape predictor. (B)~During block-streaming inference, Stage~1 predicts FSQ distributions via frame-aligned masked prediction with intra-frame axis conditioning; hard body indices, visual conditions, and estimated camera angular motion condition Stage~2 with confidence-based commitment. Expected quantizer coordinates drive continuous decoding, while hard indices propagate streaming history and causal 6-DoF PnP plus foot-contact calibration align the body to the metric Stride-2 DPVO-P64/MoGe-2 camera trajectory.}
  \label{fig:arch}
\end{figure*}

We present \textbf{TokCap}, a streaming global motion capture system that predicts full body state via a unified categorical interface and reconstructs continuous motion in metric world coordinates (Fig.~\ref{fig:arch}). Central to TokCap is decoupling state propagation from decoding: hard indices maintain a compact history across windows, while expectation decoding over predicted distributions yields smooth continuous motion without an auxiliary pose-regression head. Within each bounded chunk, a frame-aligned masked predictor recovers target frames in parallel, while a causal metric visual-odometry branch supplies angular-motion cues and pairs with geometric updates for world grounding.

Our principal contributions are threefold:
\begin{itemize}
  \item \textbf{Unified discrete state and distribution decoding.} We cast local articulation, root orientation, translation, velocity, and body shape as categorical targets using dedicated codecs. Hard indices propagate streaming history across windows, while expectation decoding recovers continuous motion without direct pose regression.

  \item \textbf{Masked streaming prediction and causal grounding.} Extending masked discrete denoising~\cite{austin2021structured,guo2024momask}, our frame-aligned predictor recovers articulation tokens in parallel within each chunk and refines root and shape tokens via confidence-based commitment. Causal metric odometry, image-plane alignment, and foot-contact calibration anchor the trajectory in world space.

  \item \textbf{Analysis of accuracy, buffering, and throughput.} Evaluations on 3DPW and EMDB isolate distribution decoding, temporal context, and geometric calibration. Among streaming methods, TokCap achieves the best results across all metrics, including 3DPW PA (37.42\,mm), MPJPE (61.89\,mm), and Accel (6.25\,m/s$^2$), EMDB-1 PA (45.37\,mm) and MPJPE (73.11\,mm), and EMDB-2 WA (79.87\,mm), W (217.51\,mm), and RTE (1.46\%), at 52.11\,FPS on RTX~4090.
\end{itemize}

\section{Related Work}
\label{sec:related}

\paragraph{Camera-space and offline world-grounded capture.}
Monocular human mesh recovery has progressed from single-image regressors that infer pose and shape from static visual cues~\cite{kanazawa2018hmr,li2022cliff,goel2023hmr2,wang2025prompthmr} to video-based architectures that aggregate temporal context for smoother camera-space estimates~\cite{kocabas2020vibe,choi2021tcmr,shen2023glot}. Recovering global trajectories in a metric world frame further requires disentangling human locomotion from camera ego-motion~\cite{hu2026cameraoperator}. Offline pipelines address this coupling through global occlusion-aware optimization~\cite{yuan2022glamr}, joint human--camera bundle adjustment~\cite{ye2023slahmr,kocabas2024pace}, decoupled SLAM and dynamic-camera trajectory lifting~\cite{shin2024wham,wang2024tram,hu2026watch}, or gravity-aligned coordinate representations~\cite{shen2024gvhmr}. While these approaches deliver strong global fidelity, their reliance on full-sequence optimization, offline SLAM, or bidirectional whole-video context prevents causal streaming output. TokCap retains the structural separation between local articulation and camera geometry, but reformulates body recovery around a bounded-context categorical interface designed for incremental streaming inference.

\paragraph{Discrete pose and motion representations.}
Discretizing continuous human kinematics into compact token vocabularies offers a structured alternative to unconstrained parameter regression. In single-image mesh recovery, TokenHMR demonstrates that vector-quantized pose tokens encode strong kinematic priors~\cite{dwivedi2024tokenhmr}, while discrete motion synthesis models rely on VQ-VAE codebooks to tokenize motion sequences for autoregressive generation~\cite{vandenoord2017vqvae,guo2022tm2t,zhang2023t2mgpt,jiang2023motiongpt,han2025atom,li2026infinitedance}. However, learned codebooks can suffer from codebook collapse or compounding multi-level residual quantization errors under hard streaming commitment. Finite Scalar Quantization (FSQ) circumvents explicit codebook optimization by constructing an implicit product grid over a small set of bounded scalar coordinates~\cite{mentzer2024fsq}. TokCap leverages FSQ to represent local articulation as a single product token per frame with intra-frame coordinate conditioning, extends the categorical interface to root kinematics and body shape via dedicated codecs, and explicitly decouples discrete state persistence from continuous reconstruction.

\paragraph{Masked discrete modeling and iterative refinement.}
Beyond tokenization, recent work explores non-autoregressive categorical prediction over discrete motion sequences. Discrete diffusion provides a general probabilistic framework via time-indexed corruption and learned reverse transitions~\cite{austin2021structured}. In human motion synthesis, masked generative models such as MoMask and MMM reconstruct masked token sequences in parallel through iterative, confidence-ranked decoding over complete offline clips~\cite{guo2024momask,pinyoanuntapong2024mmm}. In contrast to offline motion synthesis, TokCap adapts masked categorical training to causal, bounded-window streaming video capture.

\paragraph{Streaming world-grounded capture and camera geometry.}
Online global motion capture systems differ primarily in how they propagate temporal state and allocate computation between human tracking and scene geometry. Feed-forward frameworks such as TRACE and ProxyCap regress world-space motion directly for high throughput~\cite{sun2023trace,zhang2024proxycap}, whereas joint 4D human--scene methods including Human3R, UniCon3R, and JOSH3R couple human estimation with scene geometry reconstruction, trading compute against accuracy across model scales~\cite{chen2025human3r,sur2026unicon3r,liu2026josh}. Decoupled online trackers instead pair human estimation with incremental dense SLAM~\cite{onlinehmr2026,murai2025mast3rslam} or propagate continuous motion feedback across windows~\cite{li2026movelo}. TokCap avoids the overhead of joint scene reconstruction and global bundle adjustment~\cite{teed2021droidslam}: it pairs a lightweight discrete motion core with foreground-masked patch-based odometry (DPVO)~\cite{teed2023dpvo} anchored by sparse metric depth from MoGe-2~\cite{wang2025moge2}, and reconciles body and camera causally via image-plane alignment and foot-contact calibration.

\section{Method}
\label{sec:method}

Given a monocular RGB video stream containing a person, TokCap recovers local joint rotations, root orientation, camera-space translation, and body shape, and places the reconstructed motion in metric world coordinates. Operating under a strict causal chunking protocol, the system processes committed token history together with a non-overlapping block of incoming frames and emits the block once its final frame arrives; predictions exploit all observations within the active window. Figure~\ref{fig:arch} illustrates the overall architecture. A shared visual frontend extracts person detections, 2D body keypoints, and dense image features. Driven by these observations, Stage~1 predicts local articulation as finite scalar quantization (FSQ) distributions while a parallel visual-odometry branch causally tracks metric camera motion. Conditioning on committed hard body tokens, visual features, and relative camera angular motion, Stage~2 recovers root kinematics and body shape through dedicated discrete codecs. Finally, expectation-based distribution decoding reconstructs smooth continuous meshes without direct pose regression, and causal image-plane alignment and foot-contact calibration anchor the recovered body to the metric world frame.

\subsection{Compact Discrete Representation of Local Articulation}
\label{sec:tokenizer}

The motion tokenizer must balance reconstruction fidelity against token compactness, exposing a low-dimensional categorical target without sacrificing fine-grained kinematic detail. At each frame $t$, we parameterize the 21 local joint rotations as $\mathbf{x}_t\in\mathbb{R}^{126}$ via the continuous six-dimensional rotation representation~\cite{zhou2019rot6d}. Following standardization with training-set statistics, we group four consecutive frames along the channel axis and pass the resulting block sequence through a dilated temporal encoder that outputs eight scalar coordinates per original frame. Temporal block grouping captures short-range kinematic coherence during encoding, while the quantized sequence preserves a strict one-to-one alignment with output frames.

For quantization axis $a$, discrete index $j\in\{0,\dots,L_a-1\}$ maps to the normalized grid coordinate $g_a(j)=2j/(L_a-1)-1$. We bound the continuous encoder output $z_{t,a}$ and snap it to the nearest grid index via
\begin{equation}
d_{t,a}=\operatorname{round}\!\left[
 \frac{L_a-1}{2}\big(1+(1-10^{-4})\tanh z_{t,a}\big)\right],
\label{eq:fsq}
\end{equation}
yielding the quantized decoder input $\hat z_{t,a}=g_a(d_{t,a})$. A temporal block decoder recovers frame-rate rotations, followed by a lightweight frame-rate temporal tail that smooths transitions across adjacent four-frame blocks. The causal boundary policy used during streaming is detailed in Sec.~\ref{sec:streaming}. The tokenizer is trained end-to-end with rotation, forward-kinematics (FK) joint-position, and temporal smoothness losses while annealing from soft quantization to straight-through estimation. Once trained, both encoder and decoder are frozen during video-predictor optimization.

\subsection{Frame-Aligned Masked Motion Prediction}
\label{sec:mdd}

\paragraph{Frame-aligned visual context.}
We fuse heterogeneous visual cues into a single compact condition vector per frame prior to temporal modeling. Specifically, projected image features, a frozen CameraHMR full-perspective articulated-pose and weak-perspective camera prior, CLIFF bounding-box geometry, and confidence-pooled 2D ViTPose keypoint features are combined into one 512-dimensional condition vector per frame~\cite{patel2024camerahmr,li2022cliff,xu2022vitpose}. Explicit availability indicators and keypoint validity masks signal occluded or missing detections, while an intra-block positional embedding locates each frame within its four-frame tokenizer block.

A three-layer condition encoder aggregates these per-frame visual conditions over time using rotary position embeddings (RoPE)~\cite{su2024rope}. A six-layer motion decoder then performs self-attention across frame-aligned body slots and cross-attention to the encoded visual sequence. Each observed history slot embeds both its discrete axis indices and normalized grid coordinates, whereas each masked target slot receives a learned mask embedding. Because both streams preserve one token per frame and apply bidirectional attention inside the active window, occluded or viewpoint-ambiguous frames can draw upon neighboring visual and kinematic context within the current chunk.

\paragraph{Intra-frame categorical prediction.}
To avoid inconsistent coordinate combinations caused by independent marginal classification across axes, we factorize each frame's product token autoregressively along its eight quantization axes while maintaining full parallelism across frames. Given temporal decoder feature $\mathbf h_t$, an axis-level head updates a per-frame hidden state sequentially:
\begin{align}
\mathbf{s}_{t,0} &= \mathbf{h}_t,
& \boldsymbol{\ell}_{t,a} &= f_a(\mathbf{s}_{t,a}),
\notag\\
\mathbf{s}_{t,a+1} &= \mathbf{s}_{t,a}+\mathbf{E}_{a}^{\top}\mathbf{w}_{t,a},
& 0 &\leq a<7,
\label{eq:ar_axis}
\end{align}
where $f_a$ produces $L_a$ logits for axis $a$, $\mathbf E_a$ denotes its embedding table, and $\mathbf w_{t,a}$ is either the predicted probability distribution or its one-hot argmax, with the final axis ($a=7$) classified from $\mathbf{s}_{t,7}$. All target frames execute this eight-step factorization simultaneously in parallel. During training, soft probability feedback and scheduled teacher forcing supply preceding-axis states; supervision combines Gaussian-smoothed ordinal cross-entropy on masked slots with differentiable geometric losses (rotation, FK joint position, and velocity) evaluated by passing expected FSQ coordinates through the frozen motion decoder (Appendix~\ref{app:tokenizer}).

\paragraph{Root kinematics and body shape.}
Beyond local articulation, Stage~2 jointly predicts camera-space root kinematics and body shape conditioned on committed hard body indices from Stage~1, the fused visual context, and frame-to-frame camera angular motion computed from consecutive estimated rotations. Stage~2 models camera-space root orientation via three $\operatorname{asinh}$-companded discrete residual axis-angle coordinates with 128 bins each composed onto the prior rotation, models SMPL-X body shape via ten $\operatorname{asinh}$-companded discrete residual shape coordinates with 64 bins each added onto a training-fitted linear SMPL-to-SMPL-X transfer of CameraHMR's shape prior, and jointly predicts six companded camera-space translation and velocity coordinates (Appendix~\ref{app:stage2_details}). At inference, decoded root rotations pass through a strictly causal $\mathrm{SO}(3)$ quaternion exponential moving average, while decoded body shape uses a strictly causal cumulative running mean across past frames to exploit per-subject shape constancy.

\paragraph{Masked training and iterative commitment.}
We train the masked predictors under three complementary observation regimes: fully masked sequences, an observed history prefix followed by masked targets, and random frame masking. At inference, Stage~1 recovers all target articulation tokens within the current chunk in a single parallel temporal pass. Stage~2 additionally supports confidence-ranked iterative commitment: each round freezes a subset of highest-confidence categorical slots, feeds their discrete indices back as context for the next round, and keeps uncertain slots masked until the final round resolves all remaining positions.

\paragraph{Decoupling state propagation from distribution decoding.}
We explicitly separate the roles of discrete state propagation and continuous mesh reconstruction: hard decoding selects the maximum-probability index along each axis and feeds its discrete grid point into the frozen decoder, whereas expectation-based decoding preserves predictive uncertainty from the categorical distribution $p_{t,a}$ by computing a continuous sub-grid latent coordinate:
\begin{equation}
\bar z_{t,a}=\sum_{j=0}^{L_a-1}p_{t,a}(j)\,g_a(j).
\label{eq:expected}
\end{equation}
TokCap feeds these expected coordinates into the frozen motion decoder to produce smooth continuous reconstructions, while propagating hard token indices as a compact history to subsequent streaming windows.

\subsection{Bounded-Context Streaming Inference}
\label{sec:streaming}

\paragraph{Chunk scheduling and causal boundary policy.}
Each streaming step pairs previously committed token history with a non-overlapping block of $B$ incoming frames and emits the reconstructed block as soon as its final frame arrives. When decoding local articulation with the frozen tokenizer decoder, we prepend up to 20 block-aligned history frames as causal left context and retain only the active chunk outputs. Section~\ref{sec:ablation_speed} systematically evaluates the trade-off between buffering delay and motion quality induced by left-only context at the output boundary.

\subsection{Causal World-Space Reconstruction}
\label{sec:world}

\paragraph{Foreground-masked metric visual odometry.}
We build a dedicated camera branch on patch-based visual odometry (DPVO)~\cite{teed2023dpvo}, constructing a tight rectangular mask from ViTPose keypoints to exclude the dynamic foreground person and reusing the same mask to filter foreground samples during depth-based scale estimation. MoGe-2~\cite{wang2025moge2} supplies monocular metric depth on the static background at initialization and every 20 video frames thereafter; reusing the same metric 3D point maps on foreground shoulder and hip keypoints provides a causal torso-height anchor to disambiguate monocular scale--depth ambiguity (Appendix~\ref{app:geometry}).

\paragraph{Causal 6-DoF image-plane alignment.}
While the decoded body supplies a smooth camera-space pose and translation prior, observed 2D keypoints tightly constrain its projection onto the image plane. To reconcile these cues without altering pelvis-relative local articulation, we hold local joint rotations fixed and jointly solve for a small camera-space root-rotation update $\Delta\boldsymbol{\omega}_t\in\mathbb{R}^3$ and pelvis translation correction $\Delta\mathbf T_t\in\mathbb{R}^3$ in the exact bounding-box ray frame. Let $\mathbf T_t^0$ denote the decoded pelvis translation, $\mathbf q_{j,t}$ a pelvis-relative 3D joint in camera coordinates, and $(u_{j,t},v_{j,t})$ its observed normalized image ray. Linearizing $\mathbf{p}_{j,t}(\Delta\boldsymbol{\omega}_t,\Delta\mathbf T_t)\approx\mathbf q_{j,t}+\Delta\boldsymbol{\omega}_t\times\mathbf q_{j,t}+\mathbf T_t^0+\Delta\mathbf T_t$, the horizontal perspective projection constraint yields
\begin{equation}
\begin{split}
\big[\mathbf q_{j,t}\times(\mathbf e_x-u_{j,t}\mathbf e_z)\big]^{\top}\Delta\boldsymbol{\omega}_t
&+\Delta T_x-u_{j,t}\Delta T_z \\
&= u_{j,t}(q_{j,z,t}+T^0_{z,t})-(q_{j,x,t}+T^0_{x,t}).
\end{split}
\label{eq:causal_2dpnp}
\end{equation}
Combined with the analogous vertical equation, up to 12 confident joint correspondences form a regularized $6\times6$ Gauss--Newton system weighted by detection confidence and normalized by crop scale and pelvis depth.

\paragraph{Foot-contact scale calibration.}
Let $\mathbf v_t=\mathbf C_t-\mathbf C_{t-1}$ denote the uncalibrated world-space camera translation increment, and let $\mathbf u_{k,t}$ denote the displacement of camera-space foot joint $k$ after rotating consecutive observations into world axes. During near-stationary contact, relative motion satisfies $\mathbf u_{k,t}+s\mathbf v_t\approx\mathbf 0$. Selecting the ankle or foot joint with minimal residual under the current scale estimate, we apply a strictly causal gait-gated anti-phase check---verifying sufficient camera and foot displacement, anti-parallel foot-to-camera motion, and non-trivial pelvis-relative leg articulation to reject passive gliding---before accepting the closed-form least-squares scale observation
\begin{equation}
s_{\mathrm{obs}}=-\frac{\mathbf u_{k,t}^{\top}\mathbf v_t}
{\|\mathbf v_t\|^2+10^{-8}}.
\label{eq:causal_scale}
\end{equation}
Validated observations update the running scale factor via an exponential moving average, and we integrate the scaled camera increments while attenuating residual foot slip only under near-static cameras or gait-gated contact (Appendix~\ref{app:geometry}). Finally, rotating each camera-space mesh into world orientation and translating by the calibrated camera trajectory completes world-space reconstruction.

\section{Experiments}
\label{sec:experiments}

\subsection{Experimental Setup}
\label{sec:setup}

\paragraph{Datasets.}
We train the body tokenizer and fit the discrete motion codecs on large-scale motion-capture and video datasets (BEDLAM-1/2, AMASS, Human3.6M, and the 3DPW training split), and train the predictors on the subset of datasets with raw RGB videos (BEDLAM-1/2, 3DPW, MPI-INF-3DHP, COCO, and RICH; detailed in Appendix~\ref{app:data}). Evaluation is conducted on the standard in-the-wild benchmarks 3DPW-test and EMDB~\cite{vonmarcard20183dpw,kaufmann2023emdb}.

\paragraph{Evaluation metrics.}
Local camera-space reconstruction on 3DPW and EMDB-1 is evaluated using pelvis-relative mean per-joint position error (MPJPE), Procrustes-aligned MPJPE (PA-MPJPE, denoted PA), per-vertex error (PVE), and acceleration error (Accel, in m/s$^2$). Global world-space reconstruction on EMDB-2 is measured over 100-frame segments via world-aligned MPJPE (WA), world-space MPJPE (W), and relative root translation error (RTE, in percent). For representation and calibration diagnostics, we further report forward-kinematics (FK) joint error and mean normalized axis entropy for body tokenization, quantization error floors for auxiliary codecs, and normalized 2D reprojection error and camera-space pelvis-position error for image-plane alignment. Streaming efficiency and responsiveness are evaluated via per-frame component runtime (ms/frame), estimated throughput in frames per second (FPS), and estimated mean output delay (in seconds).

\paragraph{Implementation details.}
The body quantizer groups four consecutive frames into single-level 8-axis FSQ ($\mathbf{L}=(8^6,4^2)$, 22 bits/frame, one product token per frame), while Stage~2 uses dedicated discrete codecs for residual root axis-angle ($3\times128$ bins, 21 bits/frame), companded translation/velocity, and residual SMPL-X shape ($10\times64$ bins, 60 bits/frame, over a linear CameraHMR shape transfer; mapped to neutral SMPL via vertex correspondence)~\cite{pavlakos2019smplx,loper2015smpl}. Both Stage~1 and Stage~2 are trained on a single NVIDIA RTX~4090 GPU for up to 5,000 steps using AdamW with cosine decay from a peak learning rate of $3\times10^{-4}$ (effective batch sizes 192 and 32, respectively; best EMA checkpoints selected by held-out validation). At inference, the visual frontend (YOLOv8x, ViTPose-H, and CameraHMR) executes in chunk-batched BF16 with scaled dot-product attention (SDPA, $B=16/32$). The primary buffered configuration ($B=68$) retains up to 12 history frames with three Stage~2 commitment rounds, whereas low-latency streaming settings ($B\in\{4,8,16\}$) retain up to 24 history frames with one round. External causal camera tracking uses 15\,Hz Stride-2 pretrained DPVO~\cite{teed2023dpvo} with ViTPose keypoint foreground masking, anchored to metric scale and torso height every 20 video frames (1.5\,Hz) by pretrained MoGe-2~\cite{wang2025moge2}. All component timings are profiled on a single RTX~4090 GPU at $384\times512$ resolution. Complete tokenizer architectures, training schedules, and geometric calibration hyperparameters are detailed in Appendices~\ref{app:tokenizer} and~\ref{app:geometry}.

\subsection{World-Grounded Reconstruction}
\label{sec:sota}

\begin{table*}[t]
  \centering
  \resulttab
  \caption{\textbf{Streaming local and global reconstruction on 3DPW and EMDB.} Bold and underlined values denote the best and second-best results among streaming methods, respectively; dashes indicate unavailable results.}
  \label{tab:sota_main}
  \begin{tabular*}{\textwidth}{@{\extracolsep{\fill}}lrrrrrrrrrrrl@{}}
    \toprule
    & \multicolumn{4}{c}{3DPW}
    & \multicolumn{3}{c}{EMDB-1}
    & \multicolumn{3}{c}{EMDB-2}
    & \multicolumn{2}{c}{Throughput} \\
    \cmidrule(lr){2-5}\cmidrule(lr){6-8}\cmidrule(lr){9-11}\cmidrule(l){12-13}
    Method & PA & MPJPE & PVE & Accel & PA & MPJPE & Accel & WA & W & RTE & FPS & GPU \\
    \midrule
    TRACE~\cite{sun2023trace} & 50.9 & 79.1 & 95.4 & 28.6 & 70.9 & 109.9 & 25.5 & 529.0 & 1702.3 & 17.7 & \underline{24.6} & 4090 \\
    JOSH3R~\cite{liu2026josh} & -- & -- & -- & -- & -- & -- & -- & 220.0 & 661.7 & 13.1 & 15.4 & 4090 \\
    Human3R (ViT-S/672)~\cite{chen2025human3r} & 48.5 & 83.1 & 96.7 & -- & 54.1 & 82.9 & -- & 113.6 & 291.7 & 2.2 & $\sim$15 & A100 \\
    Human3R (ViT-L/896)~\cite{chen2025human3r} & 44.1 & 71.2 & 84.9 & -- & 48.5 & \underline{73.9} & -- & 112.2 & 267.9 & 2.2 & 4.8 & 4090 \\
    UniCon3R (ViT-L/896)~\cite{sur2026unicon3r} & -- & 72.5 & 86.8 & -- & -- & -- & -- & 113.7 & 285.6 & 2.3 & 2.40 & A5000 \\
    OnlineHMR~\cite{onlinehmr2026} & \underline{43.7} & \underline{69.9} & \underline{83.7} & \underline{6.4} & \underline{46.0} & 74.0 & \underline{9.0} & \underline{93.5} & 310.4 & 2.2 & 3.3 & 4090 \\
    MoVelo~\cite{li2026movelo} & 43.9 & 70.5 & 84.4 & -- & 51.4 & 76.4 & -- & 107.7 & \underline{257.9} & \underline{2.1} & 4.6 & 4090 \\
    \textbf{TokCap(Ours)} & \textbf{37.42} & \textbf{61.89} & \textbf{73.41} & \textbf{6.25} & \textbf{45.37} & \textbf{73.11} & \textbf{5.01} & \textbf{79.87} & \textbf{217.51} & \textbf{1.46} & \textbf{52.11} & 4090 \\
    \bottomrule
  \end{tabular*}
\end{table*}

Table~\ref{tab:sota_main} compares TokCap's 68-frame configuration against state-of-the-art streaming methods across local pose accuracy, global trajectory fidelity, and throughput (comparisons with offline pipelines are detailed in Appendix~\ref{app:offline}). Overall, TokCap achieves the best performance among streaming methods on all 11 metrics. On local camera-space benchmarks, TokCap attains the best 3DPW PA (37.42\,mm), MPJPE (61.89\,mm), PVE (73.41\,mm), and Accel (6.25\,m/s$^2$), as well as the best results on all three EMDB-1 metrics---surpassing OnlineHMR on EMDB-1 PA (45.37 vs.\ 46.0\,mm), beating both Human3R ViT-L/896 (73.9\,mm) and OnlineHMR (74.0\,mm) on EMDB-1 MPJPE (73.11\,mm), and reducing EMDB-1 Accel to 5.01\,m/s$^2$ (vs.\ OnlineHMR's 9.0\,m/s$^2$). These results show that bounded-window masked token inference with coupled Stage-1-FK residual root/shape prediction and expectation-based decoding yields precise articulation, accurate global body scale, and smooth temporal dynamics without any continuous pose-regression head.

In world-space reconstruction on EMDB-2, TokCap establishes the best streaming accuracy across all three global metrics, reducing WA-MPJPE to 79.87\,mm ($-13.63$\,mm below OnlineHMR's 93.5\,mm), W-MPJPE to 217.51\,mm ($-40.39$\,mm below MoVelo's 257.9\,mm and $-92.89$\,mm below OnlineHMR's 310.4\,mm), and RTE to 1.46\% ($-0.64\%$ below MoVelo's 2.1\%). At an estimated 52.11\,FPS on an RTX~4090, TokCap is over $2.1\times$ faster than TRACE (24.6\,FPS) and roughly $10.9\times$--$15.8\times$ faster than accuracy-comparable baselines (Human3R ViT-L at 4.8\,FPS, MoVelo at 4.6\,FPS, and OnlineHMR at 3.3\,FPS), whereas feed-forward trackers such as TRACE and JOSH3R suffer severe world-space drift. Architecturally, decoupling human motion into a lightweight discrete Transformer alongside a chunk-batched visual frontend avoids the per-frame cost of joint dense scene reconstruction or incremental SLAM, while conditioning Stage~2 on committed body tokens, parallel camera angular motion, and coupled discrete residual root and shape codecs exploits perspective priors while eliminating two-stage orientation mismatch.

\subsection{Representation and Geometric Ablations}
\label{sec:ablation_discrete}

\paragraph{Body articulation quantization.}
We evaluate the standalone reconstruction fidelity of our body quantizer on the test set. The learned discrete manifold achieves sub-centimeter joint accuracy (9.96\,mm FK joint error) alongside near-uniform vocabulary utilization (0.986 mean normalized axis entropy), confirming that discretization preserves fine-grained articulation with minimal loss. Detailed ablations across body-tokenizer variants and Stage~2 auxiliary quantization error floors are reported in Appendix~\ref{app:tokenizer}.

\begin{table}[!t]
  \centering
  \resulttab
  \setlength{\tabcolsep}{3pt}
  \caption{\textbf{Single-level FSQ body prediction and distribution decoding on the test set.} All rows evaluate the CameraHMR-conditioned single-level FSQ architecture with ground-truth auxiliary parameters and external cameras. The first row reports causal streaming argmax decoding; the remaining rows evaluate Hann-weighted logits from 80-frame windows with stride 40, where the last two rows decode identical logits. Errors are in mm.}
  \label{tab:discrete_ablation}
  \begin{tabular*}{\columnwidth}{@{\extracolsep{\fill}}lrrrr@{}}
    \toprule
    & 3DPW & EMDB-1 & \multicolumn{2}{c}{EMDB-2} \\
    \cmidrule(l){4-5}
    Setting & PA & PA & WA & W \\
    \midrule
    Streaming argmax & 39.87 & 49.43 & 86.98 & 293.91 \\
    \midrule
    Soft feedback, argmax & \underline{39.50} & \underline{49.33} & \underline{86.57} & \underline{291.49} \\
    Soft feedback, expectation & \textbf{38.47} & \textbf{47.24} & \textbf{84.89} & \textbf{289.03} \\
    \bottomrule
  \end{tabular*}
\end{table}

\paragraph{Single-level FSQ feedback and distribution decoding.}
Table~\ref{tab:discrete_ablation} isolates decoding rules for our single-level FSQ body predictor under fixed ground-truth auxiliary parameters and external cameras. Causal streaming argmax already provides a strong hard-commitment baseline across all benchmarks (39.87\,mm 3DPW PA, 49.43\,mm EMDB-1 PA). Aggregating overlapping windows with argmax lowers errors slightly, whereas decoding the \emph{exact same} soft-feedback logits via expectation rather than argmax yields a substantial improvement on every metric (reducing EMDB-1 PA by 2.09\,mm to 47.24\,mm), validating the advantage of distribution-based continuous reconstruction while retaining hard token indices for causal history propagation.

\begin{figure*}[t]
  \centering
  \includegraphics[width=\textwidth]{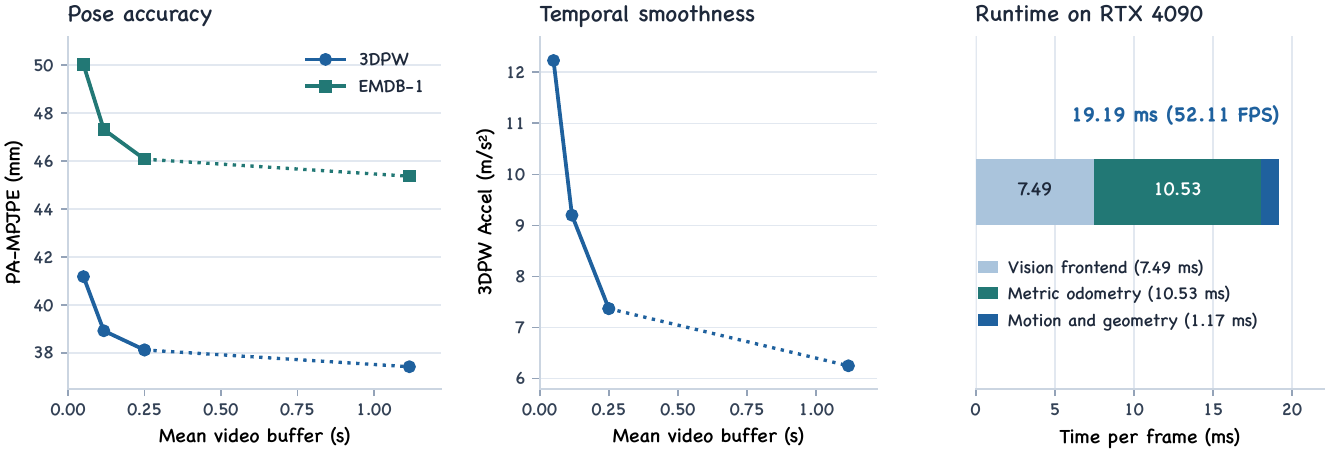}
  \Description{Pose and acceleration errors plotted against mean chunk-buffering time, together with a stacked breakdown of component runtime for the 68-frame configuration.}
  \caption{\textbf{Temporal context improves motion quality at the cost of buffering.} Left: PA-MPJPE on 3DPW and EMDB-1. Middle: 3DPW acceleration error. Both plots use mean buffering time for a 30\,FPS source. The 4--16-frame settings share history length and refinement count. The dotted connection to 68 frames also changes these settings. Right: per-frame component timings on RTX~4090 for the 68-frame system.}
  \label{fig:pareto}
\end{figure*}

\paragraph{Causal world-coordinate calibration.}
Table~\ref{tab:world_components} quantifies the cumulative contribution of each causal geometric component on EMDB-2 with the 68-frame motion predictor and metric-depth anchoring held fixed. First, replacing loose detector bounding boxes with tight ViTPose keypoint rectangles for foreground masking (paired with 15\,Hz Stride-2 DPVO) reduces uncalibrated W-MPJPE by 58.40\,mm (386.36 to 327.96\,mm) and WA by 14.14\,mm (118.47 to 104.33\,mm), as tighter human exclusion prevents dynamic foreground patches from corrupting odometry and background metric scale. Second, incorporating gait-gated causal foot-contact scale calibration yields a further 69.78\,mm drop in W-MPJPE (to 258.18\,mm) and lowers WA to 97.05\,mm by anchoring inter-frame translation scale. Finally, enabling causal 6-DoF image-plane alignment cuts normalized 2D reprojection error by 58.8\% and reduces camera-space pelvis-position error by 30.9\% without altering pelvis-relative articulation, lowering final EMDB-2 error to 79.87\,mm WA and 217.51\,mm W.

\begin{table}[!t]
  \centering
  \resulttab
  \caption{\textbf{Geometric components on EMDB-2.} With the 68-frame motion predictor and metric-depth anchoring fixed, keypoint masking, foot-contact calibration, and 6-DoF image-plane alignment progressively reduce world-coordinate error.}
  \label{tab:world_components}
  \begin{tabular*}{\columnwidth}{@{\extracolsep{\fill}}lccrr@{}}
    \toprule
    Person mask & Foot update & 6-DoF alignment & WA & W \\
    \midrule
    Detector box      & --  & --  & 118.47 & 386.36 \\
    Keypoint rectangle & --  & --  & 104.33 & 327.96 \\
    Keypoint rectangle & Yes & --  & \underline{97.05} & \underline{258.18} \\
    Keypoint rectangle & Yes & Yes & \textbf{79.87} & \textbf{217.51} \\
    \bottomrule
  \end{tabular*}
\end{table}

\subsection{Throughput, Buffering Delay, and Motion Quality}
\label{sec:ablation_speed}

\paragraph{Runtime breakdown.}
Component profiling on an RTX~4090 shows that overall runtime is governed predominantly by the chunk-batched visual frontend (7.49\,ms/frame: YOLOv8x 2.15, ViTPose-H 3.02, and CameraHMR 2.32\,ms/frame) and Stride-2 causal metric visual odometry (10.53\,ms/frame), yielding an estimated end-to-end throughput of 52.11\,FPS (19.19\,ms/frame total; Fig.~\ref{fig:pareto}, right). The masked discrete-denoising motion core---together with SMPL evaluation and causal 6-DoF geometric updates---consumes only 1.17\,ms/frame (6.1\% of total runtime; pure discrete Transformer and FSQ decoding take 0.74\,ms/frame, exceeding 1,350\,FPS). This highlights the high speed of parallel frame-aligned discrete token decoding, which introduces virtually no runtime bottleneck to the overall streaming pipeline.

\paragraph{Chunk buffering, global throughput, and motion quality.}
Increasing chunk size $B$ lengthens the initial buffering wait for a block's final frame (yielding estimated mean output delays of roughly 0.28\,s at $B=16$ and 1.15\,s at $B=68$ under a 30\,FPS reference stream). From a sustained global output perspective, larger chunks do not degrade overall throughput (52.11\,FPS at $B=68$ vs.\ 50.20\,FPS at $B=16$, where the discrete core takes 0.74 vs.\ 1.47\,ms/frame): because front-end perception and odometry run continuously per frame while the frame-aligned masked predictor decodes all $B$ target frames in parallel in a single forward pass, fixed per-chunk dispatch and history overhead are amortized over larger blocks, maintaining a high global output rate. In exchange for this modest buffering wait, larger chunks provide richer bidirectional in-chunk context (Fig.~\ref{fig:pareto}, left and middle): under matched history length and refinement rounds, growing the chunk from 4 to 16 frames markedly improves both pose accuracy and temporal smoothness; the primary 68-frame configuration further reaches 37.42\,mm 3DPW PA-MPJPE, 45.37\,mm EMDB-1 PA-MPJPE, and 6.25\,m/s$^2$ Accel.

\begin{figure*}[t]
  \centering
  \includegraphics[width=\textwidth]{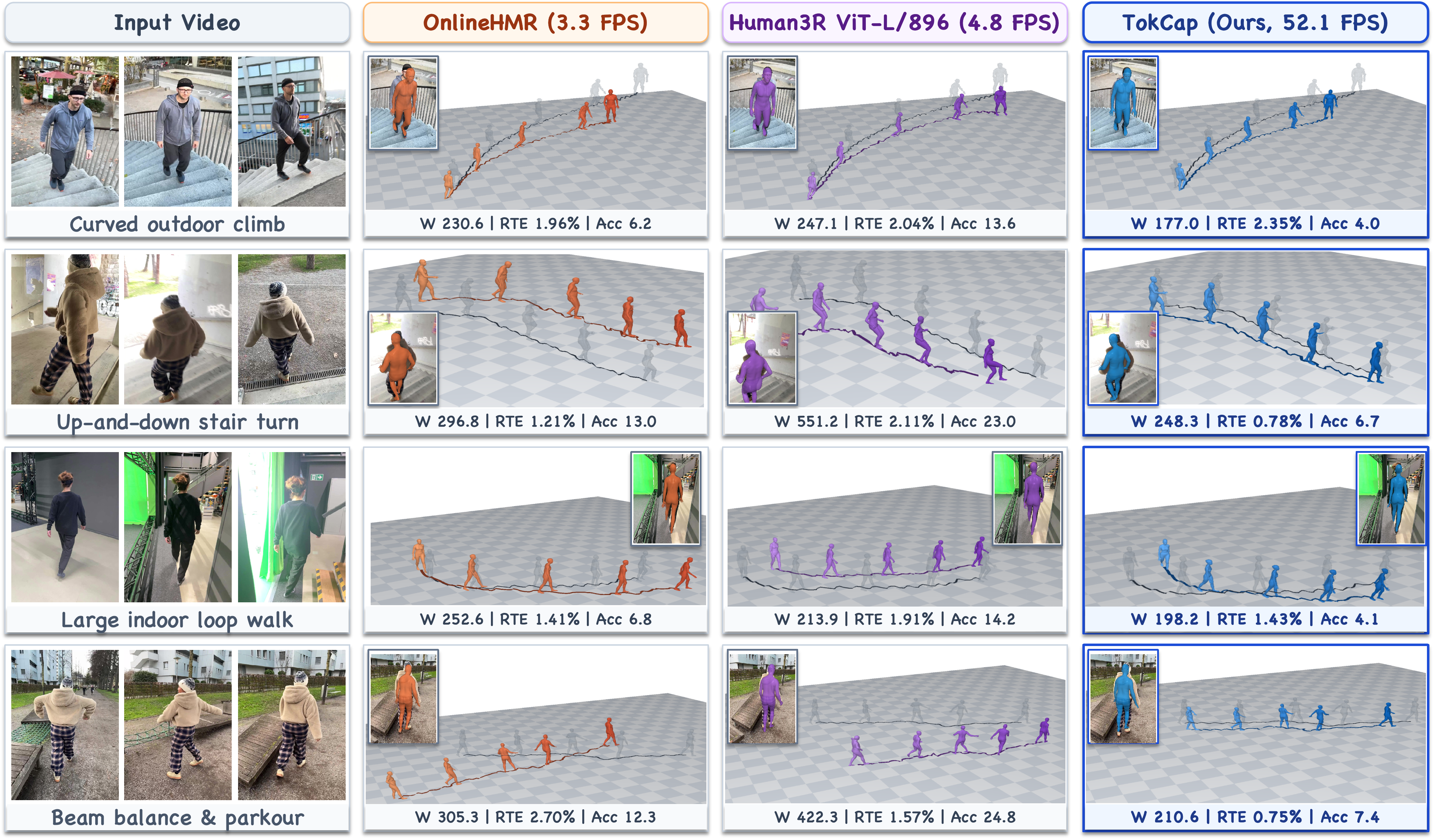}
  \Description{Four indoor and outdoor EMDB sequences (curved outdoor climb, up-and-down stair turn, large indoor loop walk, and beam balance and parkour) comparing input video, OnlineHMR, Human3R, and TokCap. Meshes and trajectories show global placement, with sequence-level metrics beneath each reconstruction.}
  \caption{\textbf{World-space trajectories under camera motion.} For each method and sequence, rigid $\mathrm{SE}(3)$ alignment to ground truth uses the first 30 frames with unit scale. Gray meshes and dark paths show the reference motion; insets show camera-space overlays. W is in mm, RTE is in percent, and Acc is in m/s$^2$.}
  \label{fig:qual}
\end{figure*}

\subsection{Qualitative Comparison}
\label{sec:qualitative}

Figure~\ref{fig:qual} qualitatively compares TokCap against OnlineHMR and Human3R across four challenging indoor and outdoor EMDB-2 sequences totaling 6,318 frames: curved stair ascent, up-and-down stair transitions, a large indoor loop, and outdoor obstacle parkour. Across all four sequences, TokCap consistently achieves the lowest global W-MPJPE, WA-MPJPE, and acceleration error, while maintaining competitive or lowest RTE. The results expose typical failure modes of the baselines. On curved stair ascent (\emph{row~1}), TokCap tracks the upward elevation arc cleanly, whereas OnlineHMR sags below the steps (230.6\,mm) and Human3R falls short near the top (247.1\,mm). During the up-and-down stair transition (\emph{row~2}), TokCap remains tightly aligned with the reference descent, whereas OnlineHMR exhibits severe vertical lift-off above the staircase (296.8\,mm) and Human3R drifts off the steps with high jitter (551.2\,mm W, 23.0\,m/s$^2$). Across the 2,661-frame indoor loop (\emph{row~3}), TokCap preserves curved-path fidelity with 1.43\% RTE, 70.7\,mm WA, and 198.2\,mm W, while both baselines diverge laterally from the ground-truth rail (252.6 and 213.9\,mm). Finally, on dynamic beam-balance parkour (\emph{row~4}), TokCap stays tightly locked to the obstacle trajectory with articulated outstretched-arm balance (210.6\,mm W, 83.9\,mm WA, 0.75\% RTE, 7.4\,m/s$^2$), whereas OnlineHMR veers diagonally off-path (305.3\,mm W, 2.70\% RTE) and Human3R shifts by over 2\,m with strong temporal jitter.

\section{Discussion and Future Work}
\label{sec:limitations}

Our runtime analysis shows that although TokCap already sustains 52.11\,FPS on an RTX~4090 with its discrete motion core and geometric calibration consuming only 1.17\,ms/frame (6.1\% of total compute), overall latency remains governed by separate visual perception and external odometry modules, while high accuracy still benefits from chunk buffering. A high-leverage direction for future work is therefore unifying visual perception and metric camera tracking into a single shared lightweight backbone, enabling ultra-low-latency small-chunk streaming ($B\in\{4,8\}$ with near-zero buffering delay) as well as lightweight real-time edge and mobile deployment.

Our unified discrete token formulation opens several promising avenues. Appendix~\ref{app:multiperson} initially demonstrates zero-retraining inference-time extension to multi-person scenes; scaling the categorical vocabulary to expressive whole-body tokens (hands and face)~\cite{li2026signgpt}, richer camera-space root codes, and interactive multi-person dynamics will further broaden applicability in animation and robotics. Because TokCap maps raw video directly into a compact discrete motion token space, it enables tight coupling between monocular perception and token-space reinforcement learning, allowing future physics-based controllers and embodied agents to optimize policies directly over motion tokens using trajectory-level physical and task rewards.

\section{Conclusion}
\label{sec:conclusion}

We presented \textbf{TokCap}, a streaming global monocular motion capture framework that unifies local articulation, root kinematics, and body shape behind a common discrete categorical interface. Our method decouples discrete state propagation from continuous reconstruction: hard token indices carry compact, regularized kinematic priors across streaming windows, while expectation-based decoding over predicted distributions reconstructs smooth continuous motion. Combined with frame-aligned masked prediction within bounded chunks and causal metric camera grounding via foreground-masked visual odometry, image-plane alignment, and foot-contact calibration, TokCap delivers leading local pose accuracy and world-space trajectory fidelity among streaming methods while maintaining high sustained throughput with a sub-millisecond discrete motion core. More broadly, this work establishes a homogeneous discrete supervision paradigm for monocular human motion capture and provides a natural token policy-space foundation for downstream generative modeling, embodied simulation, and reinforcement learning.

\bibliographystyle{ACM-Reference-Format}
\bibliography{references}

\clearpage
\appendix
\section{Data and Evaluation}
\label{app:data}

Table~\ref{tab:app_data} summarizes the native-motion datasets used to train the frozen FSQ body tokenizer, fit auxiliary codecs, and supply motion-only priors. The sources comprise BEDLAM, AMASS, Human3.6M, and the 3DPW training split~\cite{black2023bedlam,mahmood2019amass,ionescu2014h36m,vonmarcard20183dpw}. For CameraHMR-conditioned paired video training, Stage~1 and Stage~2 use the subset with raw RGB video (BEDLAM-1, BEDLAM-2, and 3DPW) plus auxiliary supervision from MPI-INF-3DHP, COCO, and RICH~\cite{mehta2017mpi,lin2014coco,huang2022rich}.

\begin{table}[t]
  \centering
  \resulttab
  \caption{\textbf{Motion data used for model and codec training.}}
  \label{tab:app_data}
  \begin{tabular*}{\columnwidth}{@{\extracolsep{\fill}}lrr@{}}
    \toprule
    Source & Records & Person-frames \\
    \midrule
    BEDLAM-1 & 37,995 & 5,379,948 \\
    BEDLAM-2 & 50,929 & 12,115,688 \\
    AMASS & 17,557 & 6,821,566 \\
    Human3.6M & 588 & 765,344 \\
    3DPW training split & 59 & 20,452 \\
    \bottomrule
  \end{tabular*}
\end{table}

All internal comparisons share a standard SMPL-X-to-SMPL evaluation convention. Predicted local rotations and SMPL-X shape coefficients are evaluated through the neutral SMPL-X body model (with zero hand and expression parameters) and mapped to the 6,890-vertex SMPL mesh via the standard sparse vertex correspondence matrix. Evaluation uses 14 joints for 3DPW and 24 for EMDB. The 3DPW-test, EMDB-1, and EMDB-2 subsets contain 34,561, 24,117, and 43,129 valid frames, respectively.

\section{Tokenizer and Predictor Details}
\label{app:tokenizer}

The tokenizer uses a width-512 encoder with kernel-3 blocks and dilations $(1,2,4,2,1)$. Its width-1024 decoder has block-level dilations $(1,2)$ and a kernel-3 output layer, giving a radius of $1+1+2=4$ blocks. A width-256 frame-rate tail adds three frames of context through two residual blocks and an output layer. The resulting radius is 19 frames, or conservatively $(4+\lceil3/4\rceil)\times4=20$ frames after block alignment. Streaming inference uses the left-context boundary policy in Sec.~\ref{sec:streaming}.

\begin{table}[t]
  \centering
  \resulttab
  \caption{\textbf{Body articulation quantization ablation.} FK joint errors are in mm; entropy is averaged over normalized axis entropies. Bold and underlined values mark the best and second-best entries, respectively.}
  \label{tab:app_tok}
  \begin{tabular*}{\columnwidth}{@{\extracolsep{\fill}}lrrr@{}}
    \toprule
    Variant & Val. FK & Test FK & Entropy \\
    \midrule
    Frame-wise FSQ, $4^{11}$ & 22.74 & 29.11 & 0.981 \\
    Four-frame FSQ, $4^{11}$ & \underline{10.93} & \underline{15.78} & \textbf{0.997} \\
    Four-frame FSQ, $8^6 4^2$, refined & \textbf{8.76} & \textbf{9.96} & \underline{0.986} \\
    \bottomrule
  \end{tabular*}
\end{table}

Table~\ref{tab:app_tok} evaluates standalone body-quantization fidelity independently of visual prediction on the test set. At an identical nominal rate of 22 bits per frame and the same quantization grid ($4^{11}$), replacing frame-wise encoding with four-frame temporal grouping nearly halves forward-kinematics (FK) joint error from 29.11 to 15.78\,mm. Transitioning to our final refined four-frame eight-axis tokenizer ($\mathbf{L}=(8^6,4^2)$) with data augmentation further reduces FK error to 9.96\,mm (8.76\,mm on validation) while sustaining a mean normalized axis entropy of 0.986, confirming near-uniform vocabulary utilization without codebook collapse. Because decoder design and training schedules also differ across these complete variants, these comparisons characterize end-to-end tokenizer configurations rather than isolating temporal grouping alone.

The Stage~1 body Transformer (39.1M parameters) has eight attention heads. Its CameraHMR input contains a 126-dimensional articulated-pose prior and three weak-perspective camera parameters~\cite{patel2024camerahmr}. The keypoint branch uses learned joint embeddings and confidence-aware attention to pool 17 detections, with a zero-initialized coordinate projection providing an additional residual. All FSQ quantization operations execute in FP32 to prevent reduced-precision rounding artifacts near bin boundaries. During training on a single RTX~4090 GPU (up to 5,000 steps, AdamW, peak LR $3\times10^{-4}$), Stage~1 uses an effective native batch size of 192 plus auxiliary 2D/3D batches with 400-step linear warmup, cosine decay to $10^{-5}$, and weight decay 0.05; Stage~2 freezes Stage~1 and trains with 16 single-window and 16 streaming-lane sequences per step (300-step warmup, cosine decay to $2\times10^{-5}$, weight decay 0.01).

\paragraph{Masked training, soft feedback, and teacher-forcing schedule.}
To cover cold-start prediction, causal continuation, and partial-observation recovery, Stage~1 samples 70\% fully masked and 30\% 12-frame prefix-conditioned sequences during the first 1,500 steps, then transitions to a 40\% / 30\% / 30\% mixture of fully masked, 12-frame prefix, and randomly masked sequences (cosine-sampled mask ratios clamped to $[0.15,0.95]$). After step 1,500, half of the prefix sequences inject mild $\pm 1$-bin token noise into the history prefix to improve robustness against streaming rollout errors. Within the eight-axis autoregressive head (Eq.~\ref{eq:ar_axis}), preceding-axis states use soft probability feedback blended with scheduled teacher forcing whose probability anneals linearly from $0.5$ to $0.0$ over the first 60\% of training steps. Stage~1 supervision combines Gaussian-smoothed ordinal cross-entropy on masked slots ($\sigma=0.65$ bins, soft weight $0.40$) with $0.80\times$ the frozen-decoder geometric objective ($1.5\,\mathcal{L}_{\mathrm{SO}(3)}+12.0\,\mathcal{L}_{\mathrm{FK}}+5.0\,\mathcal{L}_{\mathrm{vel}}$) evaluated via expected FSQ coordinates, alongside auxiliary 2D/3D supervision from MPI-INF-3DHP, COCO, and RICH through the same frozen decoder.

\subsection{Auxiliary Parameter Quantization and Error Floor}
\label{app:aux_codecs}

Beyond the 22-bit body tokenizer, Stage~2 discretizes camera-space root orientation, camera-space pelvis translation and velocity, and SMPL-X body shape via fitted parameter-specific codecs:

\paragraph{Residual camera-space root orientation.}
Because CameraHMR provides a strong full-perspective root orientation prior $\mathbf{R}_{\mathrm{prior},t}$, we parameterize the residual rotation $\Delta\mathbf{R}_t=\mathbf{R}_{\mathrm{prior},t}^{\top}\mathbf{R}_t$ by its axis-angle vector $\boldsymbol{\omega}_t\in\mathbb{R}^3$. Each component is companded via $u_{t,a}=\operatorname{clip}(\operatorname{asinh}(\omega_{t,a}/0.15)/3.0,-1,1)$, uniformly quantized into 128 bins ($d_{t,a}=\operatorname{round}(\frac{127}{2}(u_{t,a}+1))$), inverted via $\hat{\omega}_{t,a}=0.15\sinh(3.0\,\hat{u}_{t,a})$, and composed strictly onto the prior as $\hat{\mathbf{R}}_t=\mathbf{R}_{\mathrm{prior},t}\exp([\hat{\boldsymbol{\omega}}_t]_{\times})$.

\paragraph{Companded camera-space translation and velocity.}
Rather than quantizing unbounded raw 3D coordinates directly, each frame's camera-space pelvis position $\mathbf{T}_t\in\mathbb{R}^3$ (with components $T_{x,t}, T_{y,t}, T_{z,t}$) is transformed relative to CLIFF bounding-box geometry $(c_{x,t},c_{y,t},b_t)$ into six physical features:
\begin{equation}
\mathbf{f}_t=\Big[\ln\!\Big(\frac{2}{T_{z,t}b_t}\Big),\;
T_{x,t}-T_{z,t}c_{x,t},\;
T_{y,t}-T_{z,t}c_{y,t},\;
\dot{\mathbf{T}}_t\Big]\in\mathbb{R}^6,
\label{eq:app_trans_feat}
\end{equation}
combining log weak-perspective scale, crop-centered offsets, and 3D finite-difference velocity $\dot{\mathbf{T}}_t=(\mathbf{T}_t-\mathbf{T}_{t-1})\cdot\mathrm{fps}$. To preserve fine precision near typical motions while covering extreme depths and high speeds without saturation, each axis $a\in\{0,\dots,5\}$ is companded via an inverse hyperbolic sine transform fitted on training data using median $\mu_a$, robust IQR scale $\sigma_a$, and 99.9th-percentile span $\kappa_a$:
\begin{equation}
u_{t,a}=\operatorname{clip}\!\left(
\frac{\operatorname{asinh}\big((f_{t,a}-\mu_a)/\sigma_a\big)}{\kappa_a},\,-1,\,1\right),
\label{eq:app_asinh}
\end{equation}
uniformly quantized into $L_a\in(64,64,64,32,32,32)$ bins, and inverted via $\hat{f}_{t,a}=\mu_a+\sigma_a\sinh(\hat{u}_{t,a}\kappa_a)$. At decoding time, the first three decoded components recover an analytical weak-perspective translation anchor $\mathbf{T}_t^{\mathrm{anc}}$, and a causal leaky integrator fuses integrated velocity with this anchor: $\mathbf{T}_t=\mathbf{T}_t^{\mathrm{prop}}+\gamma(\mathbf{T}_t^{\mathrm{anc}}-\mathbf{T}_t^{\mathrm{prop}})$ where $\mathbf{T}_t^{\mathrm{prop}}=\mathbf{T}_{t-1}+\hat{\dot{\mathbf{T}}}_t/\mathrm{fps}$.

\paragraph{Residual SMPL-X body shape $\Delta\boldsymbol{\beta}$ ($10\times64$ bins, 60 bits/frame).}
We map the SMPL shape prior $\boldsymbol{\beta}^{\mathrm{prior}}_t$ into the SMPL-X shape basis via a fixed linear transfer matrix $\mathbf{M}$ ($\tilde{\boldsymbol{\beta}}_t=\mathbf{M}\boldsymbol{\beta}^{\mathrm{prior}}_t$), and parameterize the residual $\Delta\boldsymbol{\beta}_t=\boldsymbol{\beta}_t-\tilde{\boldsymbol{\beta}}_t$. Each residual component is companded via $u_{t,k}=\operatorname{clip}(\operatorname{asinh}(\Delta\beta_{t,k}/0.35)/3.0,-1,1)$, uniformly quantized into 64 bins ($d_{t,k}=\operatorname{round}(\frac{63}{2}(u_{t,k}+1))$), and inverted via $\hat{\beta}_{t,k}=\tilde{\beta}_{t,k}+0.35\sinh(3.0\,\hat{u}_{t,k})$.

\begin{table}[t]
  \centering
  \resulttab
  \caption{\textbf{Held-out quantization error floor of Stage~2 auxiliary codecs.}}
  \label{tab:app_aux_codecs}
  \begin{tabular*}{\columnwidth}{@{\extracolsep{\fill}}llcr@{}}
    \toprule
    Parameter & Quantization & Bits/f & Held-out Error \\
    \midrule
    Residual root (axis-angle) & $\operatorname{asinh}$, $128^3$ & 21 & 0.39$^\circ$ (geodesic) \\
    Camera trans.\ + vel. & $\operatorname{asinh}$, $64^3 32^3$ & 33 & 22.58\,mm (0.0\% sat.) \\
    Residual shape $\Delta\boldsymbol{\beta}$ & $\operatorname{asinh}$, $64^{10}$ & 60 & 0.0196 (MAE) \\
    \bottomrule
  \end{tabular*}
\end{table}

Table~\ref{tab:app_aux_codecs} reports the standalone quantization error floor of these three auxiliary codecs on the held-out validation split. Residual axis-angle root orientation incurs only 0.39$^\circ$ mean (0.22$^\circ$ median) $\mathrm{SO}(3)$ geodesic error at 21 bits/frame (0.33\% saturation), companded translation and velocity yield 22.58\,mm mean 3D pelvis error, and residual SMPL-X shape attains 0.0196 mean (0.0182 median) coefficient MAE (1.56\% saturation).

\subsection{Stage 2 Architecture, Commitment, and Training}
\label{app:stage2_details}

\paragraph{Architecture and camera angular-motion conditioning.}
Stage~2 adopts the same frame-aligned Transformer layout as Stage~1---a 3-layer RoPE condition encoder and 6-layer decoder with width 512, 8 attention heads, and dropout/drop-path 0.1---totaling 40.7M trainable parameters. To supply explicit camera ego-motion cues for root estimation, consecutive camera-to-world rotations from the parallel odometry branch yield the inter-frame rotation delta $\Delta\mathbf{R}_t=\mathbf{R}_{wc,t}\mathbf{R}_{wc,t-1}^{\top}$, whose first two rows form a 6D angular-velocity feature $\mathbf{p}_{\mathrm{ang},t}\in\mathbb{R}^6$ (zeroed on invalid or initial frames). A dedicated MLP projects $\mathbf{p}_{\mathrm{ang},t}$, adds a learned availability embedding, and sums the result into the 512-dimensional per-frame condition alongside image features, CameraHMR/CLIFF cues, pooled keypoints, and committed hard Stage~1 body indices. Training draws from a height-stratified sampling pool (50\% BEDLAM-1, 30\% BEDLAM-2, 20\% 3DPW) with random $\pm 25^\circ$ pitch and $\pm 20^\circ$ roll camera-rotation augmentation applied equivariantly to visual priors and root targets to improve robustness under steep viewpoints. At inference, decoded root rotations pass through a strictly causal $\mathrm{SO}(3)$ quaternion EMA ($\alpha=0.32$), and decoded body shape uses a strictly causal cumulative running mean over past frames.

\paragraph{Confidence-ranked iterative commitment.}
During multi-round Stage~2 inference, each auxiliary group $g\in\{\mathrm{root},\mathrm{trans},\mathrm{beta}\}$ converts its valid-bin logits $\boldsymbol{\ell}_{t,a}^{(g)}$ into probabilities $p_{t,a}^{(g)}=\operatorname{softmax}(\boldsymbol{\ell}_{t,a}^{(g)})$ and scores each frame slot by its mean peak probability across axes:
\begin{equation}
c_t^{(g)}=\frac{1}{D_g}\sum_{a=1}^{D_g}\max_{j}\,p_{t,a}^{(g)}(j).
\label{eq:app_commit_conf}
\end{equation}
Across $R=3$ non-rewriting rounds over $N$ target frames, round $r\in\{0,1,2\}$ fixes the top $k_r=\lceil N(r+1)/3\rceil-\lceil Nr/3\rceil$ highest-confidence un-committed slots (committing roughly one-third of slots per round), locks their argmax discrete indices, and feeds them back as observed context for the subsequent round until all slots are filled.

\paragraph{Loss formulation, leaky-integrator gain, and streaming-lane training.}
Stage~2 combines Gaussian-smoothed ordinal cross-entropy on masked slots (soft weight $0.35$) with differentiable geometric losses computed from a 70\% straight-through / 30\% expectation blend of decoded logits: $\mathrm{SO}(3)$ root geodesic error, coupled Stage-1-FK camera-space 22-joint error, temporal root angular-velocity error, camera-space translation Huber and multi-horizon displacement losses decoded via the causal leaky integrator with anchor gain $\gamma=0.24$, and SMPL-X residual shape $\Delta\boldsymbol{\beta}$ Huber loss (ramped linearly after step 500). Furthermore, after step 500 each update jointly optimizes 16 single-window sequences (20\% fully masked, 60\% random/prefix masked, 20\% perturbed history) alongside 16 stateful streaming lanes rolled forward over 10-frame history / 70-frame target blocks via 3-round self-committed predictions. Exposing Stage~2 to its own committed hard tokens across consecutive chunks bridges train--test mismatch and suppresses cross-window trajectory drift.

\section{Geometric Calibration Details}
\label{app:geometry}

For external camera tracking, pretrained DPVO~\cite{teed2023dpvo} runs at stride 2 (15\,Hz on 30\,FPS input) processing 64 patches per keyframe with an 8-frame local optimization window at $480\times352$ resolution, using ViTPose keypoint rectangles to mask dynamic foreground pixels from both patch tracking and 1.5\,Hz MoGe-2~\cite{wang2025moge2} depth anchoring; poses on intermediate frames are causally interpolated within each active chunk. Causal 6-DoF image alignment converts exact bbox-normalized keypoints to normalized rays using the crop scale and CLIFF crop offset. A solve is performed only when at least four finite keypoints lie inside the crop and have confidence above 0.4, the depth exceeds 0.35\,m, and crop scale exceeds 0.02. We scale the confidence-weighted equations by the inverse product of pelvis depth and crop scale, clamping this product to at least 0.05. Huber reweighting uses threshold 0.08 on the weighted $6\times6$ Gauss--Newton equations under diagonal priors $\lambda_{\omega}=0.12$ on root rotation and $(\lambda_{xy},\lambda_z)=(0.05,0.30)$ on pelvis translation, applied uniformly across both 3DPW and EMDB. Translation updates are clamped to $\pm0.45$\,m and rotation updates to $\pm0.35$\,rad before causal EMA smoothing ($\alpha_{\omega}=0.25$, $\alpha_t=0.30$).

Foot-contact calibration initializes scale to one. Before accepting a scale update under camera motion, a strictly causal gait-gated anti-phase check requires single-frame camera displacement above 8\,mm, rotated foot displacement above 4\,mm, anti-parallel cosine alignment between foot and camera displacement above 0.60, and pelvis-relative foot articulation above 5\,mm. When this check passes, the smallest foot residual is below 40\,mm per frame, and the observed scale lies within $[0.40,2.20]$, accepted values update the running scale with exponential decay 0.99. For residuals below 25\,mm per frame and single-frame camera displacement below 80\,mm, we additionally subtract 15\% of the residual foot displacement from the scaled camera increment whenever the camera is nearly stationary ($\le 8$\,mm/frame) or the gait-gated contact check holds. The corrected increments are integrated to obtain the camera translation used for world placement. Each world-space point is the corresponding camera-space point rotated into world axes and translated by this trajectory.

We reuse the 1.5\,Hz MoGe-2 3D point maps already produced for camera scale anchoring. On frames with confident shoulder and hip detections, we measure the ratio between the foreground 3D torso length $\|\mathbf{P}_{\mathrm{sh}}-\mathbf{P}_{\mathrm{hip}}\|_2$ and the predicted SMPL-X torso length; whenever this ratio falls outside a $\pm 3\%$ deadzone, we apply a bounded causal offset to the primary height coefficient $\beta_0$ (clamped to $[-1.8,0.0]$).

\section{Multi-Person Pure-Inference Extension}
\label{app:multiperson}

\begin{figure*}[t]
  \centering
  \includegraphics[width=\textwidth]{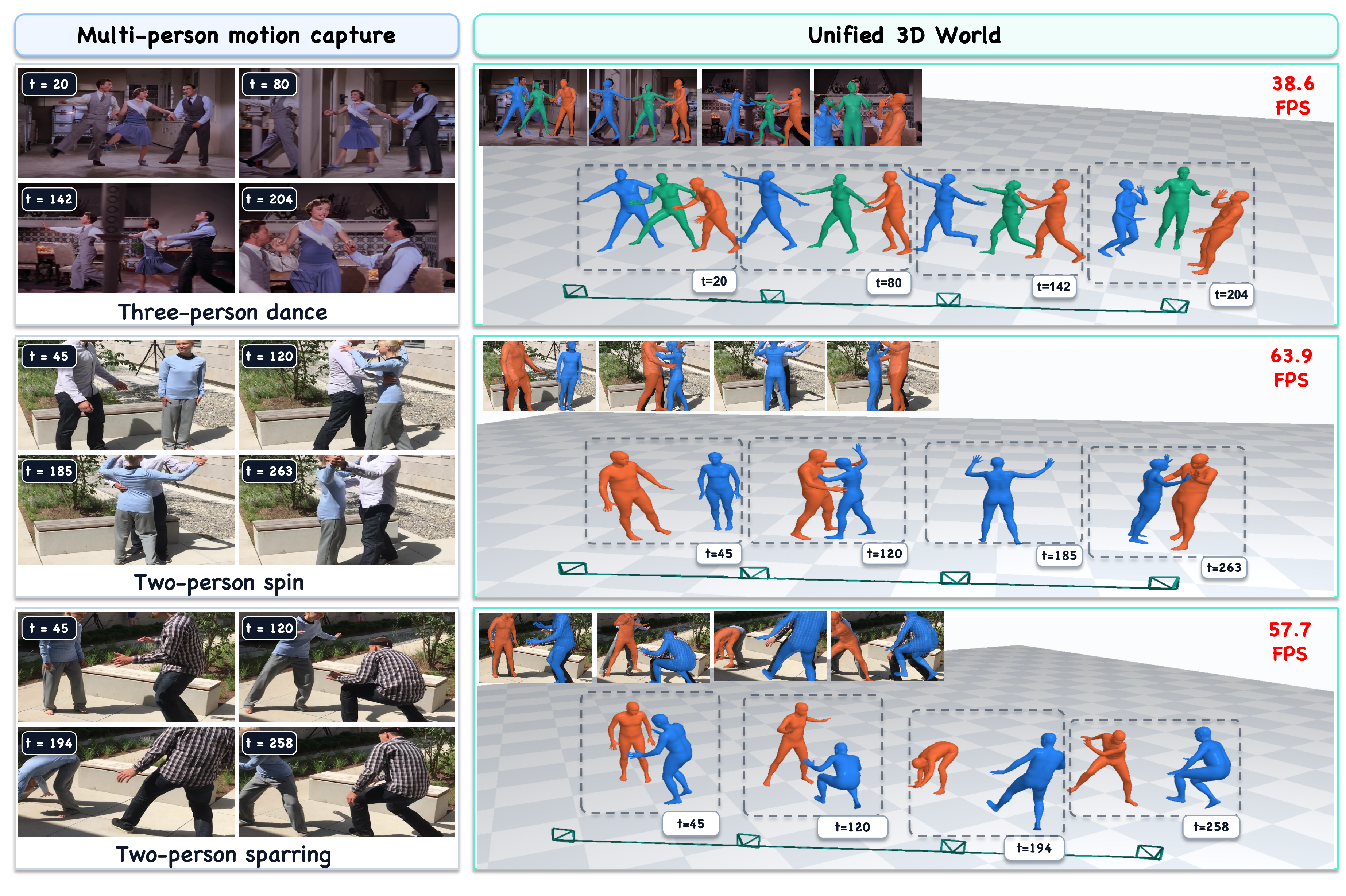}
  \Description{Three-row multi-person qualitative figure showing TokCap pure-inference results on three-person dance (38.6 FPS), two-person spin with 59-frame full-occlusion re-association (63.9 FPS), and two-person high-dynamic sparring (57.7 FPS). Left column displays four input RGB timestamps in a 2x2 grid; right column displays the four z-buffered camera-space RGB overlays above a single unified 3D studio world rollout with consistent per-subject identity colors, dashed rectangular frames, timestamp labels, and causal Metric-DPVO camera frustums.}
  \caption{\textbf{Qualitative multi-person world-grounded motion capture via pure inference.} Left: input video frames across four timestamps. Right: z-buffered multi-person camera-space RGB overlays (top inset) above all four timestamps visualized inside a single shared 3D studio world with consistent per-subject identity colors; dashed frames and timestamp labels demarcate individual moments alongside causal Stride-2 Metric-DPVO camera frustums (teal) and measured dual-stream throughput (CameraHMR + Stride-2 MoGe-2). TokCap tracks three simultaneous dancers across a long trajectory (\emph{top}), seamlessly re-associates a subject after 59 frames of complete behind-partner occlusion while preventing torso penetration (\emph{middle}), and recovers high-dynamic crouches, floor hand-plants, and recovery kicks on a unified ground plane (\emph{bottom}).}
  \label{fig:app_multiperson}
\end{figure*}

TokCap extends directly to real-time multi-person world-grounded motion capture purely at inference time. Because our camera odometry branch is scene-level ($O(1)$) and our discrete motion core operates in parallel across a batch dimension ($\le 3.2$\,ms/frame for 2--3 persons), multi-person capture requires only inference-time extensions. Table~\ref{tab:app_multiperson} and Figure~\ref{fig:app_multiperson} report measured RTX~4090 multi-person runtimes (with chunk-batched CameraHMR + Stride-2 MoGe-2) and qualitative world-space reconstructions across three multi-person clips (2--3 subjects, full native resolution, \texttt{Online-B16}). Across all clips, our batched discrete core consumes only \textbf{2.26--3.17\,ms/frame} ($>315$\,FPS), enabling \textbf{23.5--49.9\,FPS} serial and \textbf{38.6--63.9\,FPS} dual-stream (VO overlapped with 2D frontend) real-time multi-person world-grounded capture.

\begin{table}[!b]
  \centering
  \resulttab
  \caption{\textbf{Zero-retraining multi-person RTX~4090 runtime (\texttt{Online-B16}, CameraHMR + Stride-2 MoGe-2).}}
  \label{tab:app_multiperson}
  \begin{tabular*}{\columnwidth}{@{\extracolsep{\fill}}lcrrrrr@{}}
    \toprule
    Sequence (Res.) & $N$ & Front. & VO & Core+Cal & Serial & Dual \\
    \midrule
    GoodMornin1 (1475$\times$1078) & 3 & 22.2 & 16.6 & 3.74 & 23.5 & 38.6 \\
    3DPW Dancing (1080p) & 2 & 12.9 & 4.4 & 2.74 & 49.9 & 63.9 \\
    3DPW Capoeira (1080p) & 2 & 14.7 & 5.3 & 2.59 & 44.2 & 57.7 \\
    \bottomrule
  \end{tabular*}
\end{table}

\begin{table*}[t]
  \centering
  \resulttab
  \caption{\textbf{Comparison with single-image and offline global methods on 3DPW and EMDB.}}
  \label{tab:app_offline}
  \begin{tabular*}{\textwidth}{@{\extracolsep{\fill}}lrrrrrrrrrrrl@{}}
    \toprule
    & \multicolumn{4}{c}{3DPW}
    & \multicolumn{3}{c}{EMDB-1}
    & \multicolumn{3}{c}{EMDB-2}
    & \multicolumn{2}{c}{Throughput} \\
    \cmidrule(lr){2-5}\cmidrule(lr){6-8}\cmidrule(lr){9-11}\cmidrule(l){12-13}
    Method & PA & MPJPE & PVE & Accel & PA & MPJPE & Accel & WA & W & RTE & FPS & GPU \\
    \midrule
    HMR2.0~\cite{goel2023hmr2} & 44.4 & 69.9 & 82.2 & 18.1 & 60.7 & 98.3 & 19.9 & -- & -- & -- & -- & -- \\
    WHAM + DPVO~\cite{shin2024wham} & 37.5 & \underline{59.8} & 71.5 & 6.6 & 52.0 & 81.6 & 5.3 & 135.6 & 354.8 & 6.0 & \underline{9.3} & 6000 Ada \\
    TRAM~\cite{wang2024tram} & \textbf{35.6} & 63.9 & \underline{69.6} & \textbf{4.9} & 45.7 & 74.4 & \textbf{4.9} & \textbf{76.4} & \underline{222.4} & \textbf{1.4} & 0.86 & 4090 \\
    GVHMR + DPVO~\cite{shen2024gvhmr} & \underline{37.0} & \textbf{56.6} & \textbf{68.7} & -- & \textbf{44.5} & \underline{74.2} & -- & 111.0 & 276.5 & 2.0 & 4.88 & 4090 \\
    \midrule
    \textbf{TokCap (Streaming)} & 37.42 & 61.89 & 73.41 & \underline{6.25} & \underline{45.37} & \textbf{73.11} & \underline{5.01} & \underline{79.87} & \textbf{217.51} & \underline{1.46} & \textbf{52.11} & 4090 \\
    \bottomrule
  \end{tabular*}
\end{table*}

\paragraph{Qualitative multi-person analysis.}
In Figure~\ref{fig:app_multiperson}, each subject keeps a fixed identity color while dashed frames and text labels demarcate four timestamps inside a unified 3D world. In \emph{three-person dance} (top, 38.6\,FPS), all three dancers maintain stable identities and synchronized limb articulation from start ($t{=}20$) through synchronized steps and turns ($t{=}80, 142$) to finish ($t{=}204$) along parallel metric trajectories, even though the three foreground subjects frequently exceed 55\% of image area and trigger automatic skeleton-capsule masking fallback (184 frames) to protect Metric-DPVO. In \emph{two-person sparring} (bottom, 57.7\,FPS), pooled foot-contact calibration anchors both fighters onto a single shared ground plane across wide guard stances ($t{=}45$), deep crouches ($t{=}120$), inverted floor hand-plants ($t{=}194$), and kicking recoveries ($t{=}258$), showing that trained single-person discrete tokens generalize robustly to close multi-person interaction purely at inference time.

\section{Comparison with Single-Image and Offline Methods}
\label{app:offline}

Table~\ref{tab:app_offline} contextualizes TokCap (streaming, $B=68$) against representative single-image and offline global human motion capture pipelines~\cite{goel2023hmr2,shin2024wham,wang2024tram,shen2024gvhmr}. Offline systems exploit whole-sequence bidirectional context, global SLAM bundle adjustment, or multi-pass optimization over complete videos. Consequently, TRAM and GVHMR achieve lower single-frame pose error on 3DPW, but at substantially lower throughput and without causal streaming output. Operating strictly within bounded causal chunks, TokCap surpasses all listed offline baselines on EMDB-1 MPJPE, outperforms offline TRAM on EMDB-1 PA-MPJPE (45.37 vs.\ 45.7\,mm) and 3DPW MPJPE (61.89 vs.\ 63.9\,mm), and achieves the lowest EMDB-2 W-MPJPE across the entire table---surpassing offline TRAM by 4.89\,mm (217.51 vs.\ 222.4\,mm) while nearly matching its RTE (1.46\% vs.\ 1.4\%) and outperforming offline WHAM + DPVO and GVHMR + DPVO by large margins (354.8 and 276.5\,mm W; 6.0\% and 2.0\% RTE)---all at an estimated 52.11\,FPS, roughly $10.7\times$ faster than GVHMR + DPVO and over $60\times$ faster than TRAM.

\end{document}